\documentclass[twocolumn,10pt]{article}

\usepackage{mathptmx}
\usepackage[scaled=.81]{helvet}
\usepackage{courier}
\usepackage{newpxmath}
\usepackage[cal=boondoxo]{mathalfa}

\usepackage{textcomp}

\usepackage{amsmath}

\usepackage{algorithmic}

\usepackage{booktabs}
\usepackage{microtype}

\usepackage{cite}
\usepackage{graphicx}
\usepackage[dvipsnames,svgnames,x11names]{xcolor}
\usepackage[colorlinks,linkcolor=MediumSlateBlue,citecolor=MediumSlateBlue,urlcolor=MediumSlateBlue]{hyperref}

\usepackage{savetrees}

\newcommand{\IEEEauthorblockN}[1]{#1}
\newcommand{\IEEEauthorblockA}[1]{\\#1}
\newenvironment{IEEEkeywords}{\textbf{Keywords:}}{}

\newif\ifsubtoarxiv\IfFileExists{subtoarxiv.txt}{\subtoarxivtrue}{\subtoarxivfalse}

\begin{document}

\newsavebox{\firstthnx}
\NewCommandCopy\origthnx\thanks
\renewcommand\thanks[1]{\sbox{\firstthnx}{#1}}

\title{The MIT AI Systems Dataset: Environmental, Compute, and Workload Traces
\thanks{Research was sponsored by the Department of the Air Force Artificial Intelligence Accelerator and was accomplished under Cooperative Agreement Number FA8750-19-2-1000. The views and conclusions contained in this document are those of the authors and should not be interpreted as representing the official policies, either expressed or implied, of the Department of the Air Force or the U.S.\ Government. The U.S.\ Government is authorized to reproduce and distribute reprints for Government purposes notwithstanding any copyright notation herein.}
}


\author{\IEEEauthorblockN{Piotr Luszczek, Daniel J. Burrill, William Bergeron, Vijay Gadepally, Matthew Hubbell, LaToya Anderson, \\
William Arcand, David Bestor, Alexander Bonn, Chansup Byun, Michael Houle, Michael Jones, \\
Peter Michaleas, Julia Mullen, Andrew Prout, Albert Reuther, Antonio Rosa, Charles Yee, and Jeremy Kepner}
\IEEEauthorblockA{\textit{MIT}}}

\date{December 7, 2026\origthnx{Research was sponsored by the
Department of the Air Force Artificial Intelligence Accelerator and was
accomplished under Cooperative Agreement Number FA8750-19-2-1000. The
views and conclusions contained in this document are those of the
authors and should not be interpreted as representing the official
policies, either expressed or implied, of the Department of the Air
Force or the U.S. Government. The U.S. Government is authorized to
reproduce and distribute reprints for Government purposes
notwithstanding any copyright notation herein.}~${}^{,}$\origthnx{Use of this work is controlled by the %
human-to-human license listed in Exhibit 3 of %
https://doi.org/10.48550/arXiv.2306.09267}}

\maketitle
\usebox{\firstthnx}

\begin{abstract}
Improving AI systems efficiency is a critical need driven by the increasing scale of these investments.
Open data sets detailing the operations of AI systems can enable significant innovations in AI system efficiency.
To serve this goal, we present an environmental, compute, and workload
dataset from a multi-month data collection campaign in a
supercomputing facility. The data sources included both system-level
software probes and hardware readouts through kernel drivers. We also
provide the time series from the facility management units responsible
for air cooling and power
delivery.  The dataset boasts a variety of access methods and sampling
rates, and the provided collection of time series was curated over the
entire collection period and have been appropriately cross-correlated,
synchronized and filtered for accurate temporal alignment and
availability of relevant readings. This provides a unique opportunity to
look into the details of operations of a contemporary datacenter and it
enables reliable downstream analytics of the
produced data. Anonymization processes were applied
uniformly so as to retain the crucial spatial and temporal information
equivalent to the original
data thus enabling precise pin-pointing of individual values to the
unique hardware piece that produced it regardless of whether they were
the compute units such as GPUs or the operation services or the facility
equipment.  The data usage agreement requires the recipients to agree to
not attempt to deanonymize the data.
\end{abstract}

\footnote{\url{doi.org/10.1109/HPEC72120.2026.11802059}}


\section{Introduction}
\label{sec:intro}

The scale of AI systems is increasing rapidly.  Improving the efficiency
of AI systems can make a significant impact on the resources required to
produce AI models and to run them on a continual basis.
Open data sets on AI workloads can be a key enablers for AI innovation
and can play a similar role in the AI efficiency
domain~\cite{halevy2009ursndata, gadepally2019aisurvey}.
This work builds on our prior MIT Supercloud Dataset~\cite{samsi2021dcc,
Pro25}, disseminated to the
public via \textsf{dcc.mit.edu}.  Advances in AI hardware, evolving AI
workloads, and feedback on our prior work has inspired this new dataset
collected on a recent AI hardware with more data fields from the
management infrastructure along with more focused collects on specific
AI workloads.

Our contribution is a new collection of operational
and user-level metrics curated over a six-month period (as of this
writing) and synchronized
for the duration of the data ingest cycle. The dataset
spans multiple facility operations giving a
comprehensive look into the continuous functions of a large cluster or
supercomputing facility across a prolonged extent of time.
The spatio-temporal size of the collection is relatively large, which
allows it to capture long term seasonal patterns reported here in the
results section. A
major goal is to provide a dataset that could be analyzed with
generally available computing resources. The sampling rates and data
fields were selected to provide the broadest possible value in terms of
analytic capacity while minimizing the overall size of the dataset.
In addition to the 6-month longitudinal data, the collection was also
enriched to include a specific workload targeting AI tasks.
These specifically designed computational probes are meant to
benchmark a set of workloads representative of so
called ``agentic AI'' combining reacting
agents~\cite{yao2023reactsynergizingreasoningacting,wei2023chainofthoughtpromptingelicitsreasoning}
and context compaction~\cite{packer2024memgptllmsoperatingsystems} using LLM (large language model) processes that continuously query
structured language models trained specifically for
code generation~\cite{alon2020structlang}.

In addition to our MIT Supercloud Dataset~\cite{samsi2021dcc}, other
prior works include a variety of different data collection efforts.
The Fugaku supercomputer has been in operation since 2020 and remains a
source of various data streams. Fugaku was built in a uniform manner with
ARM processors featuring 512-bit vector units and no accelerators.
The initial data release included both job and power dataset in
PM100~\cite{antici2023pm100}, which was derived from
M100~\cite{borghesi2023m100} or Marconi100 tier-0 production
supercomputer accelerated with NVIDIA A100 GPUs and hosted at CINECA in
Bologna, Italy. This was followed by a similar set from Fugaku called
F-Data: a more comprehensive collection that was accompanied by a
384-dimensional vector embedding for the job submission scripts and was
released with much more
comprehensive workload information~\cite{antici2025fdata}. All of
these datasets have enabled new types comparative studies, that could even
utilize power readings in addition to other common metrics on the per-job
basis. This work has contributed to predictive research for
a priori characterization of computing jobs in a
reproducible manner and analysis independent of the software stack
and hardware-level hooks.  Related to the above collections, a well
known public dataset containing per-job power consumption readings and
totalling some 80,000 jobs that were run on CPU
cores~\cite{patel2020jobsdataset}. The data was extracted from two
production HPC clusters, with over 500 and 700 nodes, respectively.

Our new dataset goes beyond the job-power accounting and focuses on a
wider set of metrics and those include both the
environment and workload information.  The primary goal of this paper is to present the dataset to the community.
The rest of the paper is organized as follows.
An overall system description is provided followed by the logistics of
the dataset collection.
Subsequently, the targeted agentic AI collection campaign is discussed.
Some brief results from the
dataset are then presented and followed by our concluding remarks.

\section{System Description}
\label{sec:sysdesc}

\begin{table}[htb]
\caption{The major hardware specification details for the TX-GAIN system.}
\centering
\begin{tabular}{ r l }
\toprule
 System component & value \\
\midrule
\multicolumn{2}{c}{ CPU } \\
\midrule
vendor / series / model & AMD EPYC 9254 \\
cores / threads / sockets & 24 / 48 / 2 \\
boost clock: max / all & 4.15 / 3.9 GHz \\
base clock & 2.9 GHz \\
Level 3 cache & 128 MiB \\
TDP (configurable) & 200 W (200-240 W)\\
Memory type/channels & DDR5 / 12 \\
Memory transactions/bandwidth & 4800 MT/s / 460.8 GB/s \\
PCI Express & 5.0 x128 \\
\midrule
\multicolumn{2}{c}{ GPU } \\
\midrule
vendor / line / model / fabrication & NVIDA Hopper H100 / TSMC 4N \\
boost clock / transistors / area & 2 GHz / $2\times 80$ billion / 814 mm$^2$ \\
memory clock / bus width / size & 5.1 Gbps / 6144 / 192 GiB \\
interconnect & NVLink 4 600 GB/s \\
\midrule
\multicolumn{2}{c}{ Interconnect } \\
\midrule
vendor / model & Arista 7800R3 \\
non-blocking capacity & 460 Tbps \\
Ethernet & 100G \\
latency & 3.5 $\mu$s \\
line card capacity & 14.4 Tbps \\
\bottomrule
\end{tabular}
\label{tab:txgain}
\end{table}

\begin{figure}[htb]
\centering
\includegraphics[width=\linewidth]{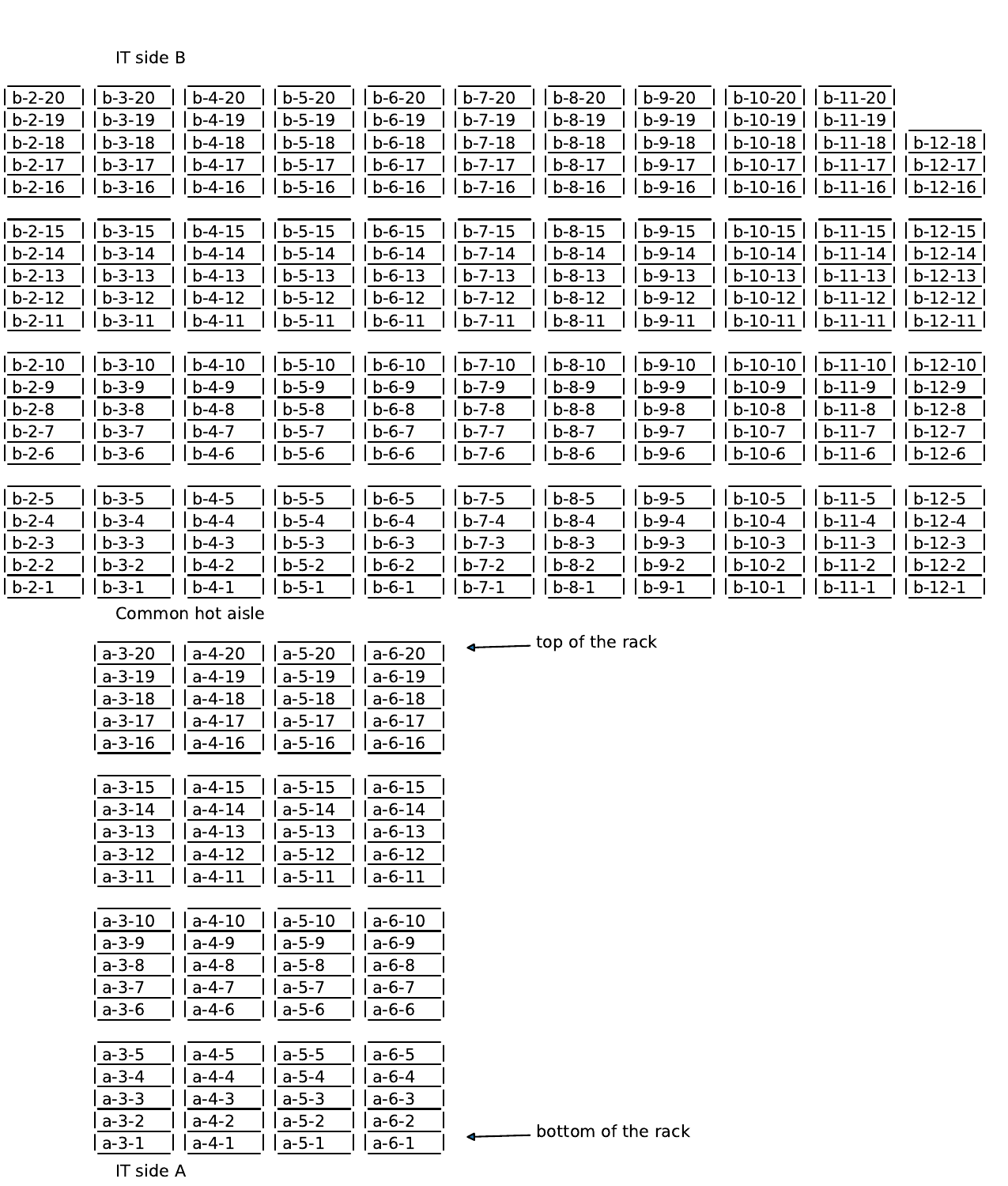}
\caption{Overview of the parts of the TX-GAIN system where the data was collected.}
\label{fig:txgain}
\end{figure}


Our supercomputing facility hosted the hardware used for the data
gathering and it featured was a uniform collection of dual AMD EPYC 9254 CPUs
paired with dual NVIDIA Hopper H100NVL GPUs, which were an about 300-node subset
of HPE DL385 nodes housed inside an air-cooled deployable EcoPod (see
Table~\ref{tab:txgain} for low-level hardware details).
Figure~\ref{fig:txgain} shows the relative layout of the A and B nodes
featured in the dataset and their physical location within two rows of
compute racks (IT sides A and B) under the top-of-the-rack switches
Arista 7800R3 Series. The system ranked 114th with Rmax = 13.39
Petaflop/s and 40th with Rpeak = 41.82 Petaflop/s on the June 2025
TOP500 ranking of the world's most powerful supercomputers.

\section{Data Logistics}

\begin{table}[htb]
\caption{Summary of the user-level and OS kernel metrics available in the data sets for both the user community and induced AI workloads.}
\centering
\begin{tabular} { c c l }
\toprule
Vendor & Provider & Description \\
\midrule
AMD    & Linux & CPU and memory active usage \\
LSF$^\dagger$ & Linux & system/user per-process load and usage \\
NVIDIA & SMI$^*$ & clocks, memory use, utilization \\
NVIDIA & SMI$^*$ & compute units', memory, and OFA$^\S$ utilization \\
NVIDIA & SMI$^*$ & power draw and temperature \\
various & Linux & local I/O reads and writes \\
VAST$^\ddagger$ & Linux & distributed I/O reads, writes, and meta-updates \\
\bottomrule
\multicolumn{3}{l}{$^*$ SMI short for System Management Interface} \\
\multicolumn{3}{l}{$^\dagger$ LSF short for  Linux Software Foundation} \\
\multicolumn{3}{l}{$^\ddagger$ OpenSFS (US) and EOFS (Europe) at \textsf{www.lustre.org}} \\
\multicolumn{3}{l}{$^\S$ OFA short for Optical Flow Accelerator} \\
\end{tabular}
\label{tab:sysdata}
\end{table}

\begin{table}
\caption{Alphabetical summary of the facility-level and operations metrics available in the data sets for both types of workloads: induced AI-specific and general workloads.}
\centering
\begin{tabular} { c l }
\toprule
sensor reading & available categories \\
\midrule
air temperature & outside, cold and hot aisles \\
air humidity & outside and inside \\
electrical current & average and nominal, various feeds \\
electrical frequency & various feeds \\
power draw & total and average \\
PUE & total for system \\
\bottomrule
\end{tabular}
\label{tab:opsdata}
\end{table}

Key goals of the new data are to provide updated
compute workloads on newer hardware with
a more comprehensive data
perspective on the operational supercomputing environment. In particular,
we wanted to connect both system-level readings available to the users
and the maintenance interface metrics available
often only to operations teams but equally important to obtain a
wholistic view of a supercomputing center and giving an opportunity to
cross-check the various data sources. These additional data inputs are
available through management interfaces exposed through RESTful APIs or
similar API end-points but rarely available to standard users of
supercomputing systems. They are often connected to external databases
for non-disruptive collection of data and thus can sustain high ingestion
rates without disrupting the operation of the main compute and storage
components. Bringing together these disparate data sources is one of our
key contribution.

The dataset we released is a unique combination of user-level
readings and system-level metrics. Recording the independent time series
from the two data streams is straightforward conceptually and can be
done with a regular sampling intervals aligned with the goal of
prescribed size limit of the overall data corpus.
Note:  not all nodes are recorded at all times and the resulting data is
a formal subset of user activity. We believe that additional value of
the dataset lies in the coordination of the two inputs. This requires
synchronization based on the time stamps either available from the
sensors or added post-mortem by the recording process. Either way,
coordinating these time stamps is essential to provide real value in the
published data. It is possible to reliably align clocks from different
samples if only a small drift is observed and the measured entities
exhibit a natural inertia over time thus a simple averaging and linear
interpolation deliver an
equivalent accuracy. A more challenging problem is reconciling the sampling
rates that are often uncoordinated and the issue is exacerbated with the
scale of the facility and the number of sensors providing data streams.
To bring the time series in-sync, the sampling rate had to be adjusted
to achieve uniformity across the datacenter data collection. This
creates a tension between high sampling frequency of some of the
system-level sensors and disruptive effects of frequent probes for some
user-level readings. More specifically, some time series information was
available at sub-second intervals while others need minute-level
sampling to limit intrusiveness of the monitoring. We resolved this by
splitting the dataset into two collections: general datacenter readings
and workload-specific sections. The former is sampled at a lower rate to
satisfy low-overhead requirement and provide long-term view of the
sampled hardware. The latter has much higher reading frequency thus
delivering a richer data view but over a much shorter duration of the
sampling period.


Finally, an important aspect of data processing for public release is
anonymization. Various anonymization processes were applied uniformly so
as to retain the crucial spatial and temporal information equivalent to
the original
data thus enabling precise pin-pointing of individual values to the
unique hardware piece that produced it regardless of whether it was
a compute unit such as GPU or a part of operation services and facility
equipment.  The data usage agreement requires recipients to agree to not attempt to deanonymize the data.


Table~\ref{tab:sysdata} presents the summary of user-level and OS kernel
metrics available in the both data sets. Also, the hardware vendor and software providing
the data are listed. Table~\ref{tab:opsdata} shows the summary
information about the values obtained from reading the hardware sensors
available in the facility management equipment such as air handlers and
power delivery units~(PDUs).

\section{Data from the AI-specific Workload}
\label{sec:specific}

\begin{figure}[htb]
\centering
\includegraphics[width=\linewidth]{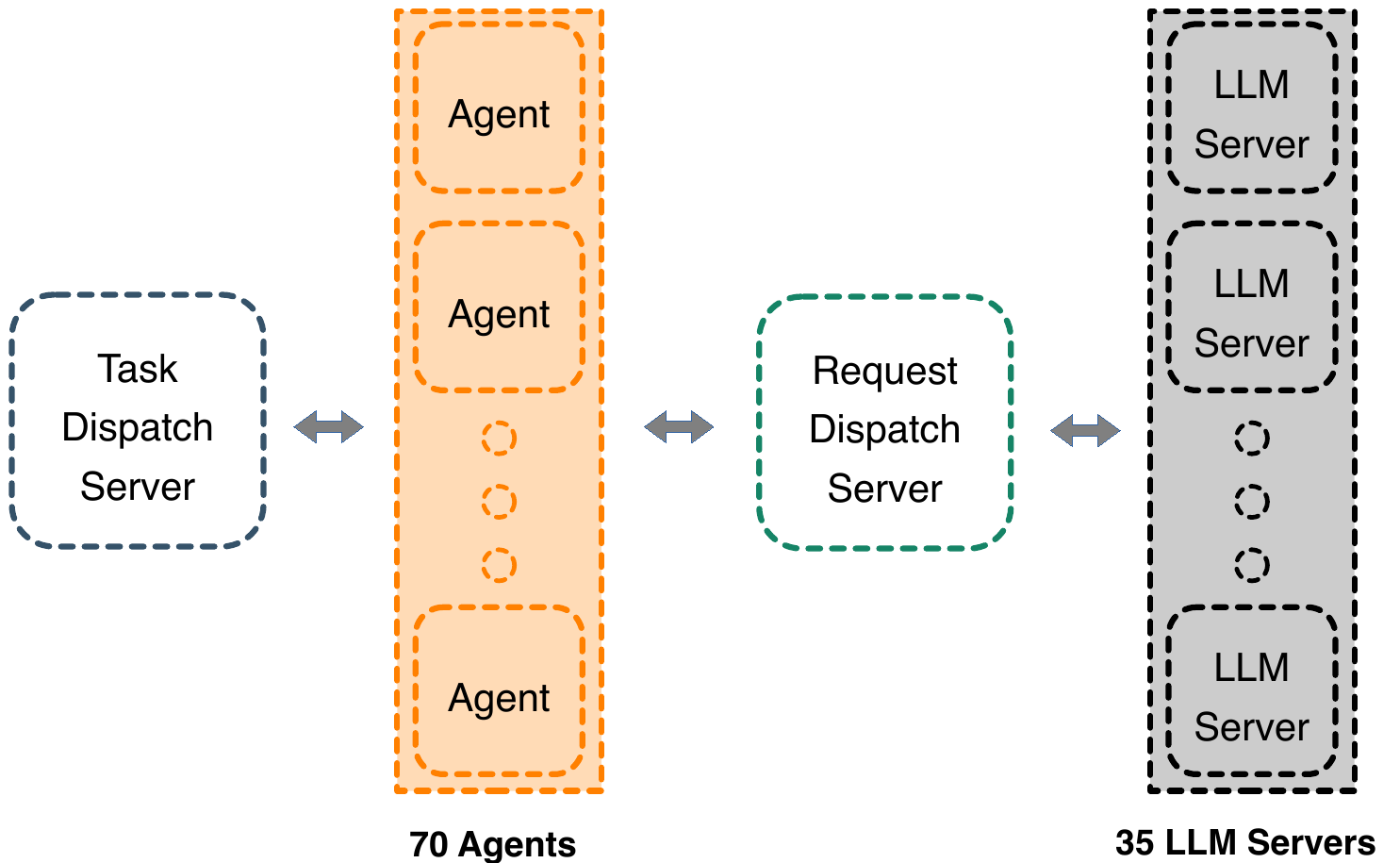}
\caption{The benchmarking architecture consisted of four layers: (1) A
task dispatch server, (2) multiple agents, (3) request dispatch server, and (4)
multiple LLM servers. The agent and LLM server layers were scaled to the size
of the system since multiple agents and LLM servers could be started
in parallel.}
\label{fig:arch}
\end{figure}

Our goal was to both obtain rich dataset from long-term general user community
jobs as well as induced AI-specific workloads, whose content we
implemented and tested prior to the data collection runs.

With the goal of collecting representative metrics showing the use of computational
resources for running LLM-based AI workloads, we developed a scalable
system that employed agentic approach to solve an endless number of
software engineering problems. When started, the agents continuously
worked on completing the tasks, which in turn generated a load on the
supercomputing resources. This induced a workload that ran for about three hours,
which was initiated by a staggered launch of the vLLM servers, and then followed
by computation using the agents' requests. Note that the number of agents was
increased during the run. The timeline of the AI-specific testing was
the following:
\begin{enumerate}
\item Launch 35 LLM servers with 1-minute delay between each server.
\item Start the request dispatch and task database servers.
\item Start the first set of 50 agents.
\item Start second set of 20 agents.
\item Shut down all components through the job scheduler.
\end{enumerate}
The software that was used to run these tests was built solely for the
purpose of benchmarking the system usage. The number of successfully
completed tasks was low and would need further development of the agents
to improve.

The architecture of the benchmarking campaign was designed to remain
scalable such that an arbitrary number of agents could be connected to
an arbitrary number of LLM servers. Figure~\ref{fig:arch} shows an
overview of the benchmarking components with the dots indicating the
potential scaling.

The task dispatch server acted as a single point for agents to request
new tasks. The database was populated with software engineering
questions from LiveCodeBench~\cite{jain2025livecodebench}. This dataset
consists of 1055 problems gathered from code competitions on social platforms. The
database has an API for the agents to request individual problems, which
are provided at random upon request. The requested problems are not
discarded, but instead continue to be available for future requests to
ensure that the agents always have tasks to work on.

The agents are written using Smol Agents as the agentic dispatch
harness~\cite{smolagents}. They attempt to solve the software
engineering problem by writing, executing, and revising code. A
configurable limit is placed on the number of attempts each agent has at
trying to solve a problem. If the problem cannot be solved within this
limit, the attempt is interrupted and recorded while the next problem is selected.

The dispatch server mediates between the agents and the LLM servers as
their only point of contact. The server processes the incoming requests
from the agents through an MCP API and distributes the requests to the
LLM servers in a round-robin fashion. Thus the LLM servers are kept busy
as long as the agents are sending in queries. This arrangement can be
considered a simple load balancing and forwarding architecture.

For the LLM serving, vLLM version
0.20.1~\cite{kwon2023efficientmemorymanagementlarge,kwon2023pagedattention}
was used and each instance was running from within a Singularity
container. Also, each server
consisted of 8 compute nodes and was running the Kimi K2.6 LLM
model~\cite{kimiteam2026kimik25visualagentic}.

\section{Results from Data Collection}
\label{sec:results}

In this section, we present samples of visual representations of the data
in our collection, whose size far exceeds the space limitations
here to exhaustively summarize in a visual form.  Instead, our goal is
only to focus on some of the most important aspects of the dataset and
leave the remaining analysis to the subsequent
publications as was the case with the original dataset~\cite{samsi2021dcc}.
We only show two specific examples that both encompass the largest
possible portion of the collected readings and span the general metrics
collection as well as the specific AI workload set.

\subsection{Results from General Workload-Metrics Recording}

\begin{figure}[htb]
\centering
\includegraphics[width=\linewidth]{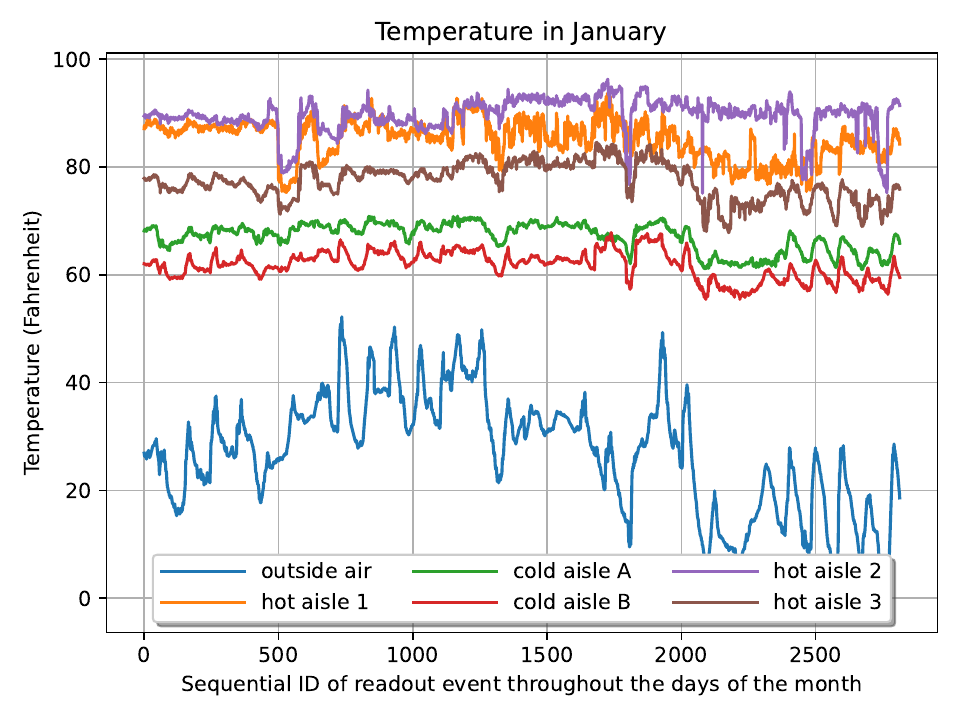}
\includegraphics[width=\linewidth]{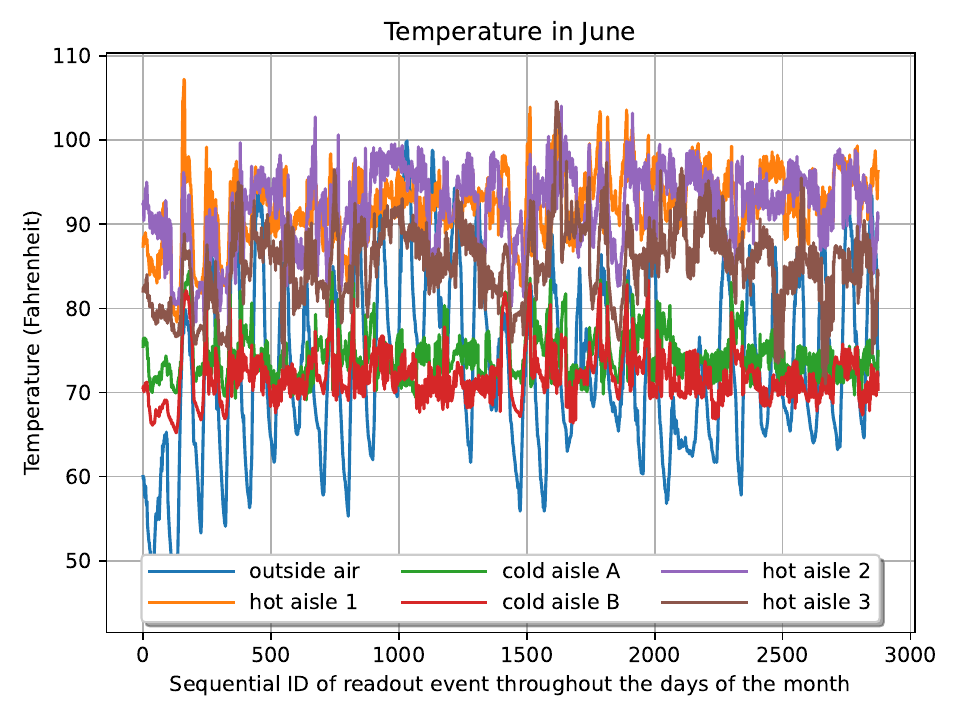}
\caption{Datacenter temperature readings in months of January and June
of 2026.}
\label{fig:tempjanjun}
\end{figure}

Figure~\ref{fig:tempjanjun} shows various temperature readings across
the datacenter sensors, which are accessible through the management
interface to the datacenter cooling hardware. The temperature of the hot
and cold aisles are essential for operations of most computing
facilities from small clusters to supercomputing- and warehouse-scale
datacenter facilities. And correlating these time series with the
exterior weather conditions allows operations teams to be proactive with
respect to cooling hardware issues and ongoing weather-related events.

To accommodate these factors, the figure shows a temperature profiles
during the entirety of two months: January and June of 2026, which are
drastically different in terms both temperature extrema and swings
across the day-night cycle. The winter months are obviously colder but they also
exhibit much smaller swings between coldest and hottest points in the
night to day transition: the top figure indicates only about 10F change
except for a few cold snaps or warming fronts that cause a more rapid
change. In contrast, the summer months, as shown at the bottom of the
figure, have higher average temperature and the night-day swings
increase 3-fold to about 30F. The data clearly shows the effect these
differences have on both air cooling aisles. Not only the temperature of
air circulating indoors  is high in general in the summer (at least 10F
higher for any time series), but some of the increases of temperature of
air coming out or into the compute hardware are dangerously high when
the cooling equipment is adapting to the rapidly changing weather
conditions.

\subsection{Results from AI-Specific Workload Runs}

\begin{figure}[htb]
\centering
\includegraphics[width=\linewidth]{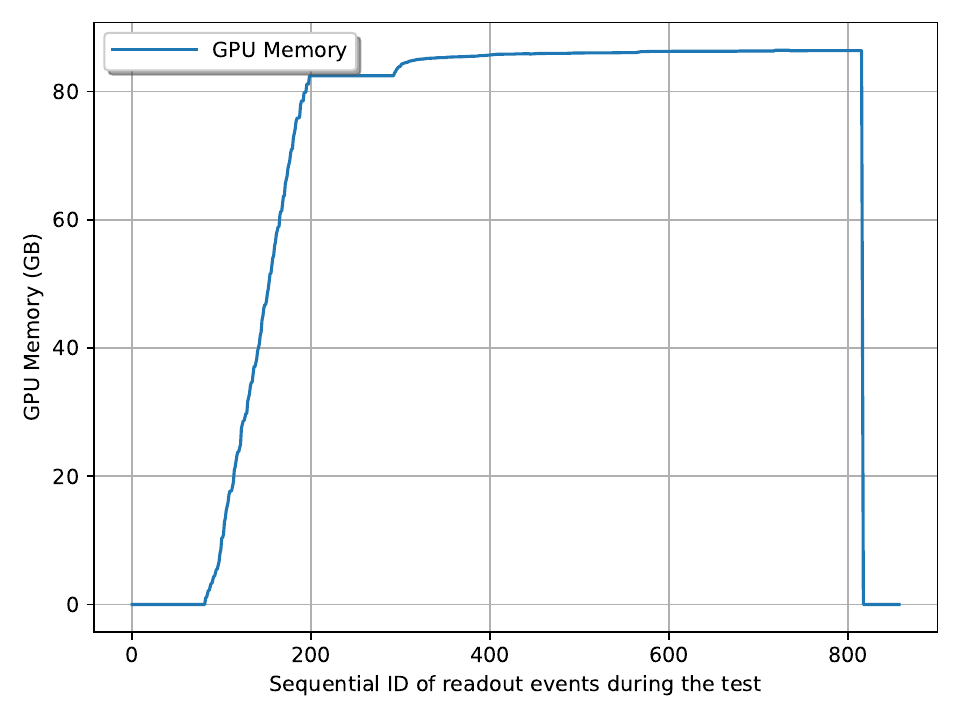}
\includegraphics[width=\linewidth]{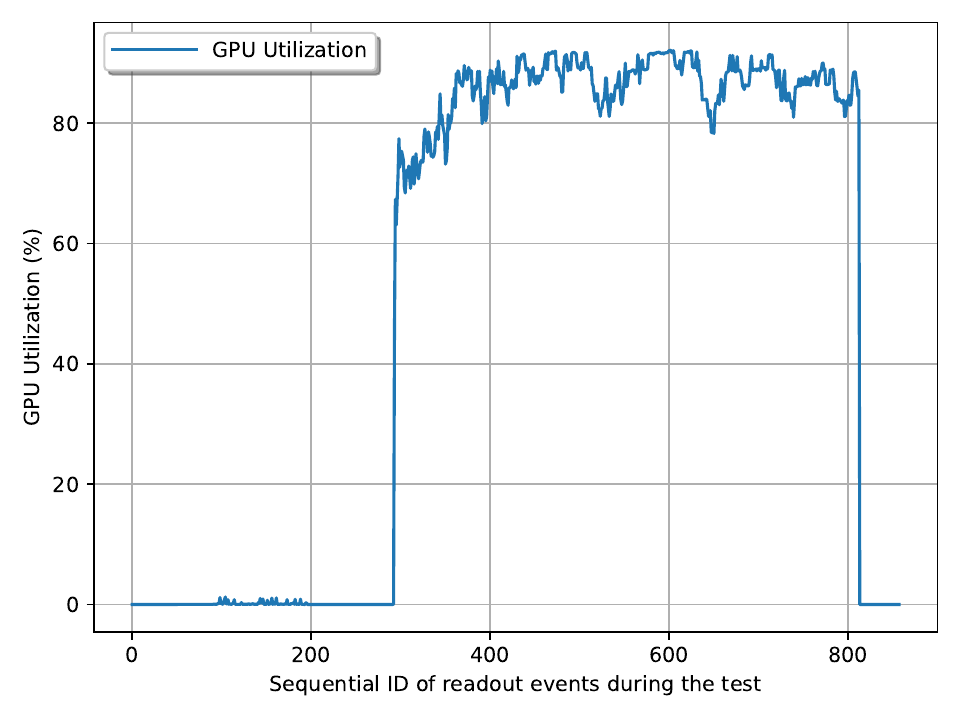}
\caption{Two user-level GPU metrics (memory and compute utilization) sampled during LLM serving through vLLM.}
\label{fig:memutil}
\end{figure}

\begin{figure}[htb]
\centering
\includegraphics[width=\linewidth]{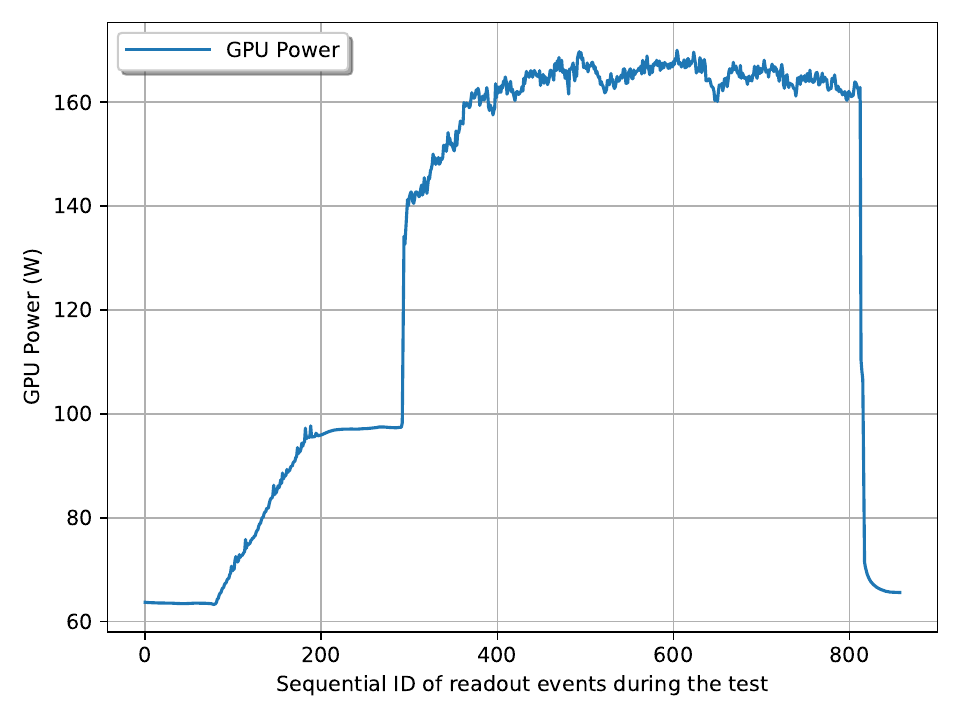}
\includegraphics[width=\linewidth]{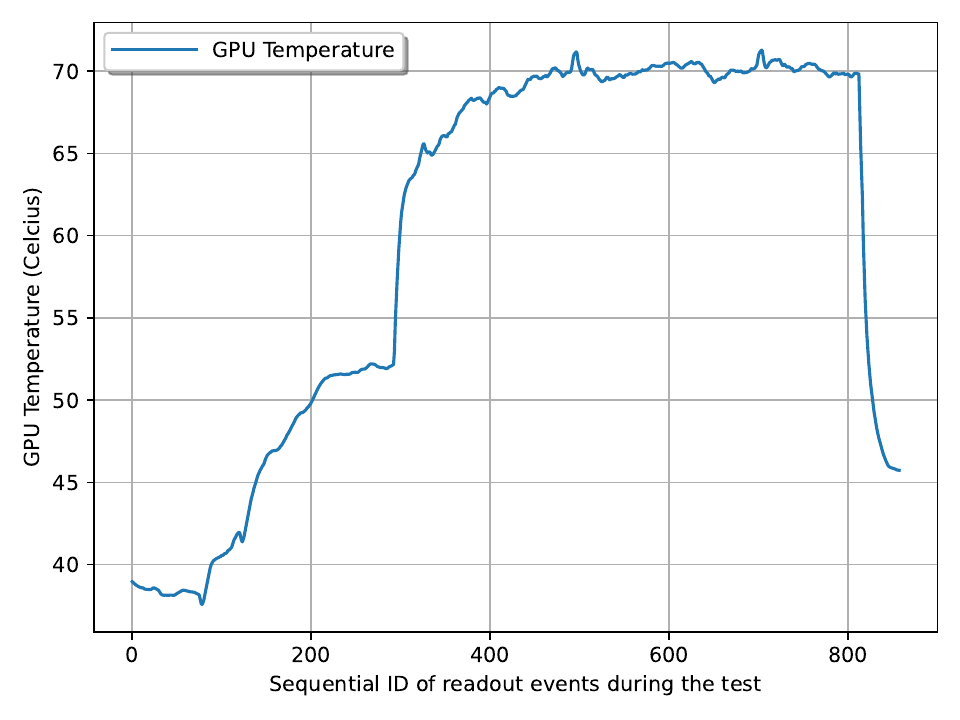}
\caption{Two datacenter-level GPU metrics (power draw and thermal envelop) sampled during LLM serving through vLLM.}
\label{fig:pwrtemp}
\end{figure}

Figures~\ref{fig:memutil} and~\ref{fig:pwrtemp} show the time series of
GPU memory usage and utilization as well as the GPU power and GPU
temperature, respectfully. The readouts of these values are averaged and
synchronized
in time and the time stamps are available in the dataset but in the
figures we only show sequential time values to simplify the exposition.
The figures are workload-specific and are unlikely to be representative
of different compute profiles. We collected the readings at higher
sampling
frequency than the general metrics collection because of the smaller
scale of the runs and ability to synchronize the data at much finer grain.

There are a few main takeaways from the figures, the primary one being
the fact that no single metric is representative of a typical AI
activity such as, in our case, serving queries from an LLM using vLLM's
for paged attention~\cite{kwon2023efficientmemorymanagementlarge}. In
particular, the utilization in the bottom of Figure~\ref{fig:memutil} does
not jump until time 300, but the memory is fully allocated by that
time as the top of the figure shows (the memory highmark starts
increasing as early as around time 100). Even though no LLM training
takes place in this workload, the
utilization can jump over 80\% while performing inference alone.
Finally, as expected, power draw is more stochastic metric than
temperature. But their respective gradients follow each other very
closely, which precludes using one to predict the other. Unlike the
power draw, temperature exhibits latent effects as visible in
the bottom of Figure~\ref{fig:pwrtemp} where the temperature after the
experiment remains high and does not dope to the initial level
immediately.



\section{Conclusions and Outlook}
\label{sec:concld}

Our AI-specific workload indicated the possibility of
improving agents' ability to solve the computing tasks, logging all
tokens for each task through the request dispatcher, and seeing what is
the capacity in terms of number of agents running. The vLLM servers
would only have had a few requests processing at any one time which
means that they are likely not being 100\% utilized (computing the
actual numbers would be the subject of further exploration).

\section*{Acknowledgments}

The authors wish to acknowledge the following individuals for their
contributions and support: Guillermo Morales, Bob Bond, Scott Van
Broekhoven, Alan Edelman, Peter Fisher, Jeff Gottschalk, Chris Hill,
Charles Leiserson, Kirsten Malvey, Lauren Milechin, Chasen Milner,
Sanjeev Mohindra, Sandy Pentland, Heidi Perry, Christian Prothmann,
Steve Rejto, Scott Ruppel, Daniela Rus, Matthew Schuyler, and Mark
Sherman.

\bibliographystyle{plainurl}
\bibliography{dcc}

\renewcommand{\_}{\underline{\phantom{x}}} 

\clearpage
\appendix

\begin{table*}[htb!]
\caption{Data columns for the readings from the user- and system-level
interfaces.}
\begin{tabular}{ p{.23\textwidth} p{.61\textwidth} }
\toprule
Dataset Column & Description \\
\midrule
cpu\_usage\_user
&
CPU time spent in user-space (applications)
\\
cpu\_usage\_system
&
CPU time spent in kernel-space (system calls)
\\
\midrule
diskio\_iops
&
I/O operation pending further progress
\\
diskio\_reads
&
Total number of read operations completed successfully
\\
diskio\_writes
&
Total number of write operations completed successfully
\\
diskio\_read\_bytes
&
sector reads multiplied by sector size (512 bytes)
\\
diskio\_write\_bytes
&
sector writes multiplied by sector size (512 bytes)
\\
lustre2\_getattr
&
Shows the count and latency of file attribute lookups.
\\
lustre2\_setattr
&
Shows the count and latency of attribute modifications
\\
\midrule
mem\_active
&
Sum of Active(anon) (anonymous pages like heap/stack) and Active(file) (file-backed pages like page cache).
\\
mem\_available
&
Sum of MemFree + Reclaimable + (part of Cached) - (watermarks for system safety)
\\
\midrule
system\_load1
&
Load 1 minute average
\\
system\_load5
&
Load 5 minute average
\\
system\_load15
&
Load 15 minute average
\\
\midrule
nvidia\_smi\_0\_clocks\_current\_graphics
&
The current operating frequency of the graphics (shader) clock in MHz of GPU 0
\\
nvidia\_smi\_1\_clocks\_current\_graphics
&
The current operating frequency of the graphics (shader) clock in MHz of GPU 1
\\
nvidia\_smi\_0\_clocks\_current\_memory
&
The current operating frequency of the memory clock in MHz of GPU 0
\\
nvidia\_smi\_1\_clocks\_current\_memory
&
The current operating frequency of the memory clock in MHz of GPU 1
\\
nvidia\_smi\_0\_clocks\_current\_sm
&
The current operating frequency of the Streaming Multiprocessor (SM) clock in MHz of GPU 0
\\
nvidia\_smi\_1\_clocks\_current\_sm
&
The current operating frequency of the Streaming Multiprocessor (SM) clock in MHz of GPU 1
\\
nvidia\_smi\_0\_memory\_free
&
The amount of unused GPU 0 memory available, in MiB
\\
nvidia\_smi\_1\_memory\_free
&
The amount of unused GPU 1 memory available, in MiB
\\
nvidia\_smi\_0\_memory\_reserved
&
Memory reserved by the GPU 0 driver/CUDA for its own internal use, rather than by applications
\\
nvidia\_smi\_1\_memory\_reserved
&
Memory reserved by the GPU 1 driver/CUDA for its own internal use, rather than by applications
\\
nvidia\_smi\_0\_memory\_total
&
The total amount of onboard GPU 0 memory available in MiB
\\
nvidia\_smi\_1\_memory\_total
&
The total amount of onboard GPU 1 memory available in MiB
\\
nvidia\_smi\_0\_memory\_used
&
The amount of GPU 0 memory currently occupied by active contexts (processes), in MiB
\\
nvidia\_smi\_1\_memory\_used
&
The amount of GPU 1 memory currently occupied by active contexts (processes), in MiB
\\
\midrule
nvidia\_smi\_0\_power\_draw
&
The last measured GPU 0 power consumption of the entire board, in Watts
\\
nvidia\_smi\_1\_power\_draw
&
The last measured GPU 1 power consumption of the entire board, in Watts
\\
nvidia\_smi\_0\_temperature\_gpu
&
The core GPU 0 temperature in Celsius
\\
nvidia\_smi\_1\_temperature\_gpu
&
The core GPU 1 temperature in Celsius
\\
nvidia\_smi\_0\_utilization\_gpu
&
Percent of the past sample period during which one or more kernels were executing on the GPU 0 (percentage of time, not percentage of compute power)
\\
nvidia\_smi\_1\_utilization\_gpu
&
Percent of the past sample period during which one or more kernels were executing on the GPU 1 (percentage of time, not percentage of compute power)
\\
nvidia\_smi\_0\_utilization\_memory
&
Percent of time over the past sample period during which global GPU 0 (device) memory was being read or written
\\
nvidia\_smi\_1\_utilization\_memory
&
Percent of time over the past sample period during which global GPU 1 (device) memory was being read or written
\\
nvidia\_smi\_0\_utilization\_ofa
&
Percent of time over the past sample period during which the GPU 0 Optical Flow Accelerator (OFA) was in use
\\
nvidia\_smi\_1\_utilization\_ofa
&
Percent of time over the past sample period during which the GPU 1 Optical Flow Accelerator (OFA) was in use
\\
\bottomrule
\end{tabular}
\label{tab:datacols}
\end{table*}

\begin{table*}[htb!]
\caption{Data columns for the readings obtained from the facility
operations equipment.}
\begin{tabular}{ p{.39\textwidth} p{.49\textwidth} }
\toprule
Dataset Column & Description \\
\midrule
ita\_starline\_a\_frequency
&
Starline pod I Side A frequency
\\
  ita\_starline\_a\_current\_1
&
Starline pod I Side A current sensor 1
\\
  ita\_starline\_a\_current\_2
&
Starline pod I Side A current sensor 2
\\
  ita\_starline\_a\_current\_3
&
Starline pod I Side A current sensor 3
\\
  ita\_starline\_a\_average\_line\_current
&
Starline pod I Side A average current from sensors 1, 2, and 3
\\
  ita\_starline\_a\_total\_power
&
Starline pod I Side A total power
\\
  ita\_starline\_b\_frequency
&
Starline pod I Side B frequency
\\
  ita\_starline\_b\_current\_1
&
Starline pod I Side B current sensor 1
\\
  ita\_starline\_b\_current\_2
&
Starline pod I Side B current sensor 2
\\
  ita\_starline\_b\_current\_3
&
Starline pod I Side B current sensor 3
\\
  ita\_starline\_b\_average\_line\_current
&
Starline pod I Side B average current from sensors 1, 2, and 3
\\
  ita\_starline\_b\_total\_power
&
Starline pod I Side A total power
\\
  itb\_starline\_a\_frequency
&
Starline pod II Side A frequency
\\
  itb\_starline\_a\_current\_1
&
Starline pod II Side A current sensor 1
\\
  itb\_starline\_a\_current\_2
&
Starline pod II Side A current sensor 2
\\
  itb\_starline\_a\_current\_3
&
Starline pod II Side A current sensor 3
\\
  itb\_starline\_a\_average\_line\_current
&
Starline pod II Side A average current from sensors 1, 2, and 3
\\
  itb\_starline\_a\_total\_power
&
Starline pod II Side A total power
\\
  itb\_starline\_b\_frequency
&
Starline pod II Side B frequency
\\
  itb\_starline\_b\_current\_1
&
Starline pod II Side B current sensor 1
\\
  itb\_starline\_b\_current\_2
&
Starline pod II Side B current sensor 2
\\
  itb\_starline\_b\_current\_3
&
Starline pod II Side B current sensor 3
\\
  itb\_starline\_b\_average\_line\_current
&
Starline pod II Side B average current from sensors 1, 2, and 3
\\
  itb\_starline\_b\_total\_power
&
Starline pod II Side B total power
\\
itb\_dx\_system\_1\_average\_outside\_air\_temperature\_from\_Sides
&
Average temperature of outside air inlet
\\
itb\_dx\_system\_1\_average\_outside\_air\_humidity\_from\_Sides
&
Average humidity of outside air inlet
\\
  average\_cold\_aisle\_temperature\_for\_ita
&
Average cold aisle temperature for Side A
\\
  average\_cold\_aisle\_temperature\_for\_itb
&
Average cold aisle temperature for Side B
\\
  hot\_aisle\_temperature\_1
&
Hot aisle temperature from sensor 1
\\
  hot\_aisle\_temperature\_2
&
Hot aisle temperature from sensor 2
\\
  hot\_aisle\_temperature\_3
&
Hot aisle temperature from sensor 3
\\
  ita\_humidity\_1
&
Side A humidity from sensor 1
\\
  ita\_humidity\_2
&
Side A humidity from sensor 2
\\
  itb\_humidity\_1
&
Side B humidity from sensor 1
\\
  itb\_humidity\_2
&
Side B humidity from sensor 2
\\
  system\_total\_it\_power
&
Total system power delivered to compute Sides
\\
  pue
&
Power Usage Effectiveness
\\
  system\_total\_power
&
Total system power drawn from main electrical feed
\\
  itb\_dx\_system\_1\_selection\_of\_operating\_envelope
&
Operating envelope for EcoPod
\\
\bottomrule
\end{tabular}
\label{tab:modbus}
\end{table*}

In this appendix, we include much more detailed information about the
dataset and its data acquisition logistics to facilitate the
dissemination and use of the collection and to enable similar efforts to
be undertaken by other computing centers.

To this end, Table~\ref{tab:datacols} shows the data columns and their
descriptions for the readings from the user- and system-level
interfaces. Table~\ref{tab:datacols} shows the data columns and their
descriptions for the readings obtained from the facility operations
equipment.

\clearpage

\end{document}